\pdfoutput=1
\documentclass[10pt,twocolumn,letterpaper]{article}
\usepackage[pagenumbers]{cvpr}
\usepackage{amsthm}
\usepackage{algorithm}
\usepackage{algpseudocode}
\newtheorem{proposition}{Proposition}

\usepackage{colortbl}
\definecolor{dopplerteal}{HTML}{EEF3F0}
\definecolor{dopplerink}{HTML}{526B63}
\definecolor{tablegray}{HTML}{F1F2F3}
\usepackage{tabularx}
\definecolor{cvprblue}{HTML}{617B91}
\usepackage[pagebackref,breaklinks,colorlinks,allcolors=cvprblue]{hyperref}
\def\confName{CVPR}
\def\confYear{2027}
\title{\texorpdfstring{%
  \begin{tabular}{@{}c@{\hspace{0.4em}}c@{}}
    \smash{\begin{minipage}[c]{2.9em}
      \centering\includegraphics[width=\linewidth]{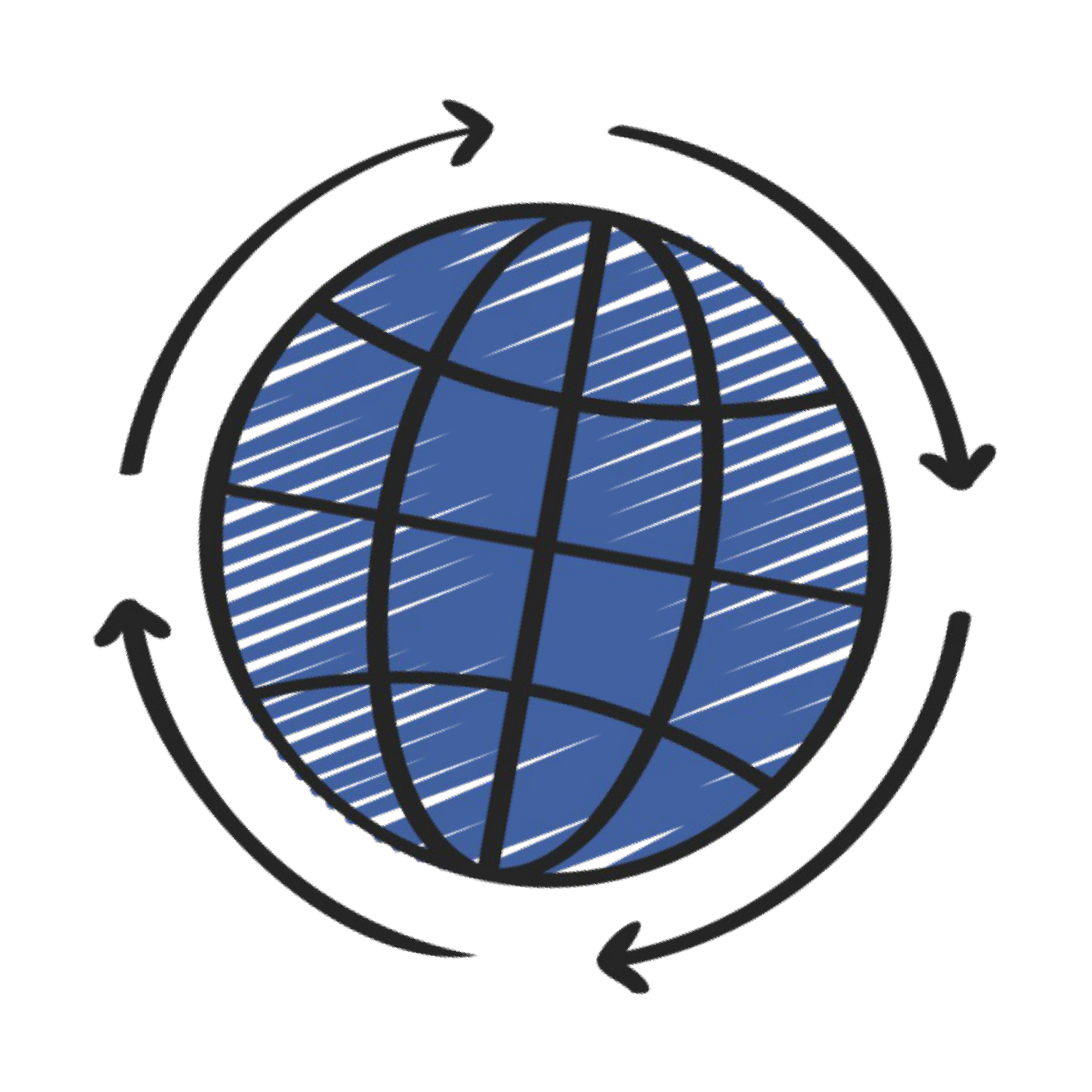}
    \end{minipage}}
    &
    \begin{tabular}[c]{@{}c@{}}
      PAIRS: Causal Adaptation of World Model Agents \\
      through Test-time Paired Action Attribution
    \end{tabular}
  \end{tabular}\vspace{-2.8pt}
}{PAIRS: Causal Adaptation of World Model Agents through Test-time Paired Action Attribution}}
\author{%
Hanrui Xu\textsuperscript{1,2}\quad
Zongji Yu\textsuperscript{1,3}\quad
Bo Peng\textsuperscript{1,3}\quad Yingjun Shang\textsuperscript{1,3}\quad
Run Liu\textsuperscript{1,3}\\[0.2em]
Chen Gong\textsuperscript{3}\quad
Chaochao Lu\textsuperscript{1\textdagger}\\[0.4em]
{\normalsize \textsuperscript{1}Shanghai Artificial Intelligence Laboratory\quad
\textsuperscript{2}Fudan University\quad
\textsuperscript{3}Shanghai Jiao Tong University}%
}
\hypersetup{pdfauthor={Hanrui Xu, Zongji Yu, Bo Peng, Yingjun Shang, Run Liu, Chen Gong, Chaochao Lu}}
\begin{document}
\maketitle
\makeatletter
\begingroup
  \renewcommand{\thefootnote}{}
  \let\@footnotetext\H@@footnotetext
  \long\def\@makefntext#1{\noindent#1}
  \footnotetext{\textsuperscript{\textdagger}Corresponding author.}
\endgroup
\makeatother
\begin{abstract}
Action-conditioned world models (AWMs) are essential for model-based planning, yet environment dynamics often shift at deployment time.
Existing test-time adaptation methods accumulate past observational transitions to recalibrate the predictor.
Such retrospective updates lag behind the current decision and confound state variation with the causal effect of actions on task outcomes.
To address this challenge, we model dynamics-shift adaptation from a causal perspective and present \textbf{PAIRS}, a framework driven by \emph{executed counterfactual supervision}.
Grounded in the potential outcomes framework, PAIRS treats candidate action sequences as interventions, executes alternative branches from the same restored state, and compares their measured task outcomes.
This paired causal attribution removes initial-state confounding and provides direct, timely supervision to train a lightweight action adapter with a calibrated gate, while keeping the world model and base controller fixed.
Once trained, the adapter applies reusable causal action corrections in a single forward pass and transfers zero-shot across JEPA world-model planners, such as from LE-WM to C-JEPA.
Across eight control tasks, \textbf{PAIRS} achieves $69.6\%$ average success under shifted dynamics and $78.3\%$ under nominal dynamics, outperforming the frozen baseline by $26.1$ percentage points.
Our code and checkpoints are available at \href{https://github.com/OpenCausaLab/PAIRS}{\textcolor{blue}{https://github.com/OpenCausaLab/PAIRS}}.
\end{abstract}

\section{Introduction}
\label{sec:intro}

\begin{figure}[t]
  \centering
  \includegraphics[width=\columnwidth]{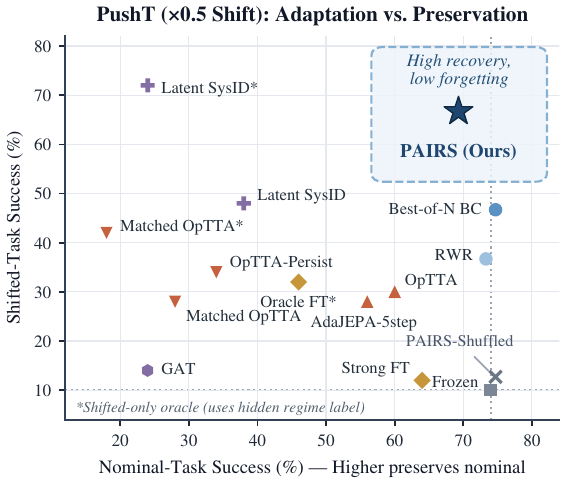}
  \caption{\textbf{Adaptation--preservation trade-off on shifted PushT.}
  Nominal versus shifted task success under $0.5\times$ action attenuation across test-time adaptation families. PAIRS occupies the high-recovery, low-forgetting region without hidden regime labels.}
  \label{fig:pareto-teaser}
\end{figure}

Reliable action execution is increasingly important for model-based control.
World models (WMs) support planning by predicting future states in a latent space~\cite{hafner2019planet,hafner2020dreamer}, and action-conditioned world models (AWMs) further incorporate candidate actions to predict how each action affects the next environment state~\cite{lewm2026,causaljepa2026}.
In practical deployment, however, environment dynamics are rarely static.
For example, a rotated action mapping changes the direction of a push, command attenuation weakens applied forces, and actuation delay changes when a command takes effect.
This raises a key question: once dynamics shift, how can an AWM-based agent adapt reliably at test time?

\begin{figure*}[t]
  \centering
  \includegraphics[width=1.0\linewidth]{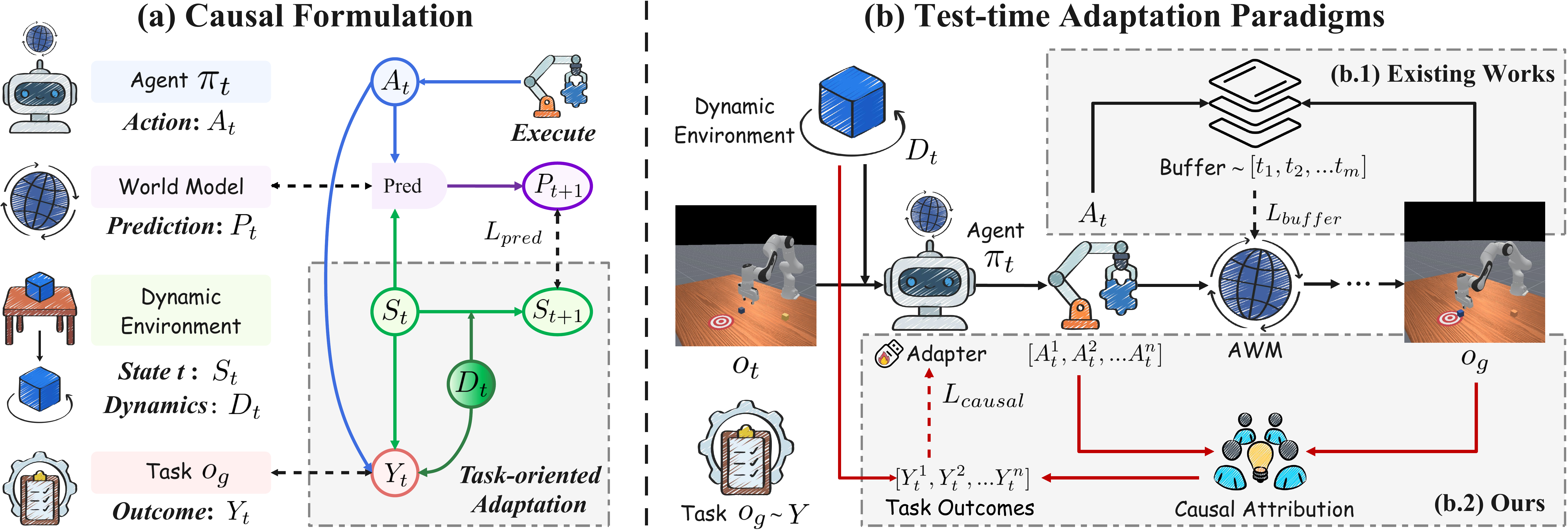}
  \caption{\textbf{Causal formulation and test-time adaptation paradigms.}
  \textbf{(a)} From state $S_t$, the agent selects action $A_t$, while the AWM predicts $P_{t+1}$ and dynamics $D_t$ govern the realized state $S_{t+1}$ and task outcome $Y_t$ relative to goal $O_g$. PAIRS uses $Y_t$ for task-oriented adaptation.
  \textbf{(b.1)} Existing methods adapt the AWM using factual transitions accumulated in a buffer.
  \textbf{(b.2)} PAIRS executes alternative actions $\{A_t^1,\ldots,A_t^n\}$ from a shared context and attributes their paired task outcomes $\{Y_t^1,\ldots,Y_t^n\}$ to update the action adapter.}
  \label{fig:causal}
\end{figure*}

During deployment, shifted environment dynamics inevitably disrupt the next-state predictions of a pretrained AWM.
They can introduce unobserved environment factors~\cite{lewm2026}, alter the deterministic transition dynamics~\cite{causaljepa2026}, and disturb subsequent actions as the environment evolves~\cite{resani2026dojepa}.
To adapt continuously during task execution, existing methods recalibrate the world-model predictor on recent transitions.
For example, AdaJEPA~\cite{adajepa2026} uses each observed transition as a self-supervised signal for prediction, JEPA-TTT~\cite{jepattt2026} maintains a persistent update buffer alongside a pretrained reward head, and OpTTA~\cite{mete2026optta} adds planning-aware test-time updates.
However, the same action can lead to different task outcomes under different environment dynamics and decision states~\cite{causaljepa2026,lewm2026}.
Relying indiscriminately on past executed actions cannot accurately attribute how shifted dynamics affect the current state, and often trades nominal performance for limited recovery under shifted dynamics, as shown in Figure~\ref{fig:pareto-teaser}.
Conversely, the task outcomes induced by alternative actions under the same decision state directly characterize the effect of the shifted dynamics.
We therefore examine how shifted dynamics alter the task outcomes of alternative action sequences, and use these measured task outcomes directly for adaptation.

Motivated by this view, we formulate test-time adaptation through the potential outcomes framework~\cite{rubin1974potential,holland1986}, which characterizes the causal effects of alternative actions under shifted dynamics.
From the same restored decision state, the agent executes multiple alternative action branches in the environment and measures their corresponding task outcomes.
Each alternative branch is counterfactual to the originally planned action, and restoring the shared decision context makes its outcome directly observable.
We then use paired comparisons of these measured task outcomes for causal attribution, cancelling initial-state variance and showing directly which action is more effective under the shifted dynamics.
This causal formulation connects action interventions to task outcomes through the environment dynamics, as illustrated in Figure~\ref{fig:causal}(a, b.2).

Building on the potential outcomes framework, we introduce \textbf{PAIRS}, a test-time adaptation framework for AWM-based agents using \emph{executed counterfactual supervision}.
The core idea is to test what would happen under alternative actions by executing them from the same restored state and comparing their measured task outcomes.
During adaptation, PAIRS keeps the pretrained world model and base controller fixed while training a lightweight action adapter from these paired task outcomes.
Measured outcome differences define pairwise preferences between alternative action sequences, guiding the adapter through a pairwise probability-ratio causal loss combined with a task-preservation objective and a calibrated gate.
Once trained, the action adapter corrects subsequent actions in a single forward pass without repeating alternative executions, while leaving the base controller unchanged under nominal dynamics.

Experiments across eight control tasks show that \textbf{PAIRS} reaches $69.6\%$ average final-step success under shifted dynamics and $78.3\%$ under nominal dynamics, outperforming the frozen baseline by $26.1$ percentage points.
Controlled ablations verify the value of learning action corrections from paired, measured task outcomes rather than prediction updates alone.
Moreover, the action adapter transfers zero-shot from LE-WM~\cite{lewm2026} to the object-centric C-JEPA~\cite{causaljepa2026} planner without retraining, improving shifted PushT success from $23.3\%$ to $50.7\%$.

Our contributions are as follows:
\begin{itemize}
    \item We formulate test-time adaptation under dynamics shifts through the potential outcomes framework, attributing causal action effects by comparing alternative action sequences from the same restored decision context.
    \item We propose \textbf{PAIRS}, which trains a lightweight action adapter with a calibrated gate from executed counterfactual supervision while keeping the world model and controller fixed.
    \item We demonstrate strong recovery under shifted dynamics and preserved nominal performance across eight control tasks, validate paired task-outcome supervision, and show zero-shot transfer across AWM-based planners.
\end{itemize}

\section{Related Work}
\label{sec:related}

\subsection{Action-Conditioned World Models}
\label{sec:related-world-models}

Learning how actions change future states or observations is central to
model-based planning and control. Latent world models such as World
Models~\cite{ha2018worldmodels}, PlaNet~\cite{hafner2019planet},
Dreamer~\cite{hafner2020dreamer,hafner2025dreamerv3}, and
TD-MPC2~\cite{hansen2024tdmpc2} condition learned transitions on actions
and optimize behavior through imagined rollouts or local trajectory
planning. Action-conditioned visual foresight~\cite{finn2017visualforesight}
and transformer AWMs~\cite{ma2024awm} plan robot motion directly from
pixels, while recent joint-embedding models including
DINO-WM~\cite{zhou2025dinowm}, V-JEPA~2~\cite{assran2025vjepa2},
LE-WM~\cite{lewm2026}, and C-JEPA~\cite{causaljepa2026} further improve
visual prediction and latent structure. Despite these advances, most
methods evaluate actions through a transition model learned under fixed
environment dynamics. When those dynamics shift, the same action may
induce a different transition and invalidate the learned action ranking.
We study how action selection adapts when transition dynamics shift.

\subsection{Test-Time Adaptation under Dynamics Shifts}
\label{sec:related-dynamics}

Adapting control to changing dynamics is a long-standing problem in robotics
and reinforcement learning. Common strategies infer latent dynamics or context
from recent interaction, learn online adaptive policies, or update a learned
model with target-environment data~\cite{nagabandi2018adapt,yu2017uposi,rakelly2019pearl,kumar2021rma}.
Another line of work grounds or transforms actions via inverse-dynamics models
such as GAT~\cite{hanna2017gat}, GARAT~\cite{desai2020garat}, and latent
action-residual identification~\cite{soni2026sandwich}. Building on
test-time training~\cite{sun2020ttt}, latent world-model adaptation methods
including AdaJEPA~\cite{adajepa2026}, JEPA-TTT~\cite{jepattt2026},
Do-JEPA~\cite{resani2026dojepa}, and OpTTA~\cite{mete2026optta} update
the predictor online or with planning-aware objectives from observed
transitions. While these approaches can recalibrate predicted transitions,
their supervision remains factual: each interaction reveals only the
transition following the selected action. Consequently, improved transition
prediction does not by itself identify which alternative action yields a
better task outcome from the same decision state~\cite{lambert2020objective}.
We address this gap by executing alternative action sequences in the shifted
environment and learning directly from their task outcomes.

\subsection{Causal and Counterfactual Attribution}
\label{sec:related-causal}

Reasoning about how alternative actions would affect future outcomes is
central to causal decision making and counterfactual inference. Formalized
by the potential outcomes framework~\cite{rubin1974potential,holland1986},
counterfactual estimation has been widely studied in observational
representation learning~\cite{johansson2016counterfactual,shalit2017ite}
and sequential treatment-effect models~\cite{bica2020crn,melnychuk2022causal}.
In physical reasoning and reinforcement learning, CoPhy~\cite{baradel2020cophy}
predicts the result of unobserved interventions, while counterfactual policy
search and data augmentation methods~\cite{buesing2019woulda,lu2020counterfactual,pitis2020coda,armengolurpi2024caiac}
synthesize alternative trajectories using structural models or local causal
influence. Because such counterfactuals rely on observational assumptions or
learned simulators, their accuracy degrades under dynamics shifts. We instead
restore a shared decision state and execute alternative action sequences under
the shifted dynamics, obtaining paired task outcomes as direct supervision for
action adaptation.

\section{Problem Formulation}
\label{sec:preliminaries}

\subsection{Background}
\label{sec:wm-adaptation}

\begin{figure*}[t]
  \centering
  \includegraphics[width=1.0\linewidth]{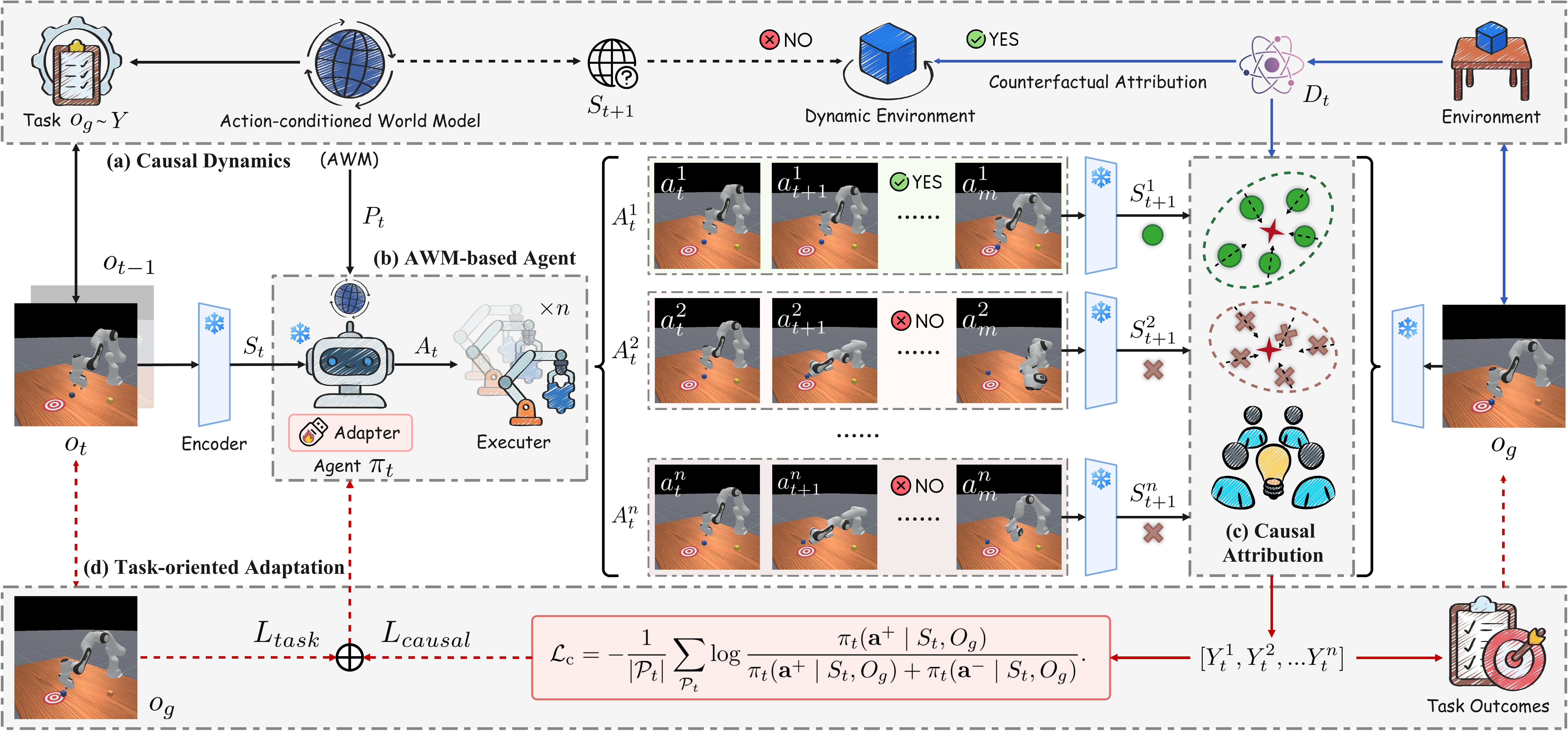}
  \caption{\textbf{Overview of PAIRS.}
  \textbf{(a)} A dynamics shift changes the environment response to the same action, as formalized by the causal dynamics model in Figure~\ref{fig:causal}.
  \textbf{(b)} At each decision state, the AWM-based agent samples multiple candidate action sequences.
  \textbf{(c)} Causal attribution compares task outcomes and constructs the preference set.
  \textbf{(d)} The action adapter is updated with the causal preference objective.}
  \label{fig:pipeline}
\end{figure*}

We study finite-horizon model-based control supported by an action-conditioned world model (AWM)~\cite{hafner2019planet,hafner2020dreamer,zhou2025dinowm,lewm2026,causaljepa2026}.
In our setting, the task objective, observation space, and action space remain fixed at test time, while transition dynamics shift relative to training.

At decision step $t$, the encoder maps the current observation $O_t$ to a latent state $S_t = E_\eta(O_t)$.
Given $S_t$ and a candidate action $A_t$, the AWM predicts the next state $P_{t+1} = F_\phi(S_t, A_t)$ to approximate the true environment transition $S_{t+1} \sim p_D(\,\cdot\mid S_t, A_t)$:
\begin{equation}
 S_{t+1}\sim p_D(\,\cdot\mid S_t,A_t),
 \qquad
 P_{t+1}=F_\phi(S_t,A_t),
 \label{eq:wm-transition}
\end{equation}
where $D$ denotes the environment dynamics, $p_D$ is the true transition distribution, and $F_\phi$ is the learned predictor with parameters $\phi$.
Let $D_{\mathrm{train}}$ denote the training dynamics and $D_{\mathrm{test}}$ denote the fixed dynamics in a test condition.
When a dynamics shift occurs at test time with $D_{\mathrm{train}} \ne D_{\mathrm{test}}$, the transition distribution changes accordingly:
\begin{equation}
\begin{aligned}
 S_{t+1}^{\mathrm{train}} &\sim p_{D_{\mathrm{train}}}(\,\cdot\mid S_t,A_t), \\
 S_{t+1}^{\mathrm{test}} &\sim p_{D_{\mathrm{test}}}(\,\cdot\mid S_t,A_t), \\
 p_{D_{\mathrm{train}}}(\,\cdot\mid S_t,A_t)
 &\ne p_{D_{\mathrm{test}}}(\,\cdot\mid S_t,A_t).
\end{aligned}
\label{eq:wm-dynamics-shift}
\end{equation}
Under $D_{\mathrm{test}}$, the frozen predictor $F_\phi$ mispredicts the states induced by $A_t$ because of this transition mismatch.

Existing works observe that recent transitions reflect how the environment has changed and store historical transitions in a buffer to update the predictor~\cite{adajepa2026,jepattt2026}.
However, the same action can yield different task outcomes under different environment dynamics and decision states~\cite{causaljepa2026,lewm2026}.
Relying indiscriminately on past executed actions cannot accurately attribute how shifted dynamics affect the current state.
We instead examine how shifted dynamics alter the task outcomes of alternative action sequences, and use these measured task outcomes directly to adapt action selection.

\subsection{Potential Outcomes under Dynamics Shifts}
\label{sec:causal-formulation}

Because shifted dynamics change how the same action affects the current state, the agent must determine which alternative actions yield better task outcomes under $D_{\mathrm{test}}$ and attribute those outcome differences to the shifted dynamics.

Specifically, let $a$ denote a candidate action and let $Y_t^{D_{\mathrm{test}}}(a)$ denote the potential task outcome obtained if $a$ were executed from the same state $S_t$ under the test dynamics $D_{\mathrm{test}}$.
Let $O_g$ be the goal observation, $\operatorname{Rollout}(S_t, a; D)$ be the resulting trajectory, and $R$ be the task outcome evaluator.
Combining Equation~\eqref{eq:wm-transition} with Equation~\eqref{eq:wm-dynamics-shift} gives
\begin{equation}
 Y_t^{D_{\mathrm{test}}}(a)
 =R\!\left(\operatorname{Rollout}
 \left(S_t,a;D_{\mathrm{test}}\right),O_g\right).
 \label{eq:potential-test-outcome}
\end{equation}
Without counterfactual comparison, executing the selected action of the agent reveals only a single outcome, while the outcomes of alternative actions remain unobserved.
To attribute test-time adaptation to the shifted dynamics through measured task outcomes, we adopt the potential outcomes framework~\cite{holland1986,rubin1974potential} and capture pairwise causal action contrasts via
\begin{equation}
\mathcal{C}_t
=
\left\{
\Delta Y_t^{D_{\mathrm{test}}} \!\left(\operatorname{do}[A_t=a]-\operatorname{do}[A_t=a']\right)\right\}_{a,\,a'}.
\label{eq:counterfactual-attribution-set}
\end{equation}
The contrast set in Equation~\eqref{eq:counterfactual-attribution-set} collects the outcome differences produced by intervening with alternative actions from the same state $S_t$ under $D_{\mathrm{test}}$.
For each candidate $a$, $\operatorname{do}(A_t=a)$ specifies the action intervention~\cite{pearl2009causality}, and $R(\operatorname{Rollout}(S_t,a;D_{\mathrm{test}}), O_g)$ gives its outcome.

\subsection{Task-Oriented Causal Dynamics}
\label{sec:causal-model}

Building on the formulation in Section~\ref{sec:causal-formulation}, we represent an AWM-based agent with four components defining task-oriented causal dynamics.

As shown in Figure~\ref{fig:causal}(a), the \emph{agent} $\pi_t$ observes the current state $S_t$ and selects an action $A_t$, while the \emph{world model} $F_\phi$ predicts the action-conditioned next state $P_{t+1} = F_\phi(S_t, A_t)$.
Meanwhile, the \emph{environment} evolves under dynamics $D$ to produce the realized state $S_{t+1}$.
The \emph{task} specifies a goal observation $O_g$ and evaluates the resulting trajectory $\tau_t$ through an outcome evaluator $R$, which maps the trajectory and goal to a scalar task outcome:
\begin{equation}
 Y_t=R(\tau_t,O_g),
 \qquad
 \tau_t=\operatorname{Rollout}(S_t,A_t;D).
 \label{eq:task-outcome}
\end{equation}
Thus, $O_g$ defines the target goal, while $Y_t$ is the measured task outcome of executing action $A_t$.

Existing adaptation interfaces update the prediction branch by reducing the discrepancy between $P_{t+1}$ and the observed next state $S_{t+1}$.
Our formulation instead treats the action $A_t$ as the intervention whose consequence is evaluated directly by $Y_t$.
Section~\ref{sec:method} operationalizes this formulation by proposing alternative action sequences from one restored context, executing them under $D_{\mathrm{test}}$, comparing their measured task outcomes, and training an action adapter from those comparisons.

\section{Method: PAIRS}
\label{sec:method}

In this section, we present \textbf{PAIRS}, an AWM-based adaptation framework that applies causal attribution to achieve task-oriented test-time adaptation under shifted dynamics.

As established in Section~\ref{sec:preliminaries}, test-time adaptation requires comparing the task outcomes of alternative actions under shifted environment dynamics.
PAIRS follows the four components in Figure~\ref{fig:pipeline}.
The AWM-based agent first proposes alternative action sequences, and matched executions from the same restored state reveal their task outcomes.
Causal attribution then converts these measured outcome differences into pairwise action preferences.
Finally, these preferences optimize a causal preference loss to update a lightweight action adapter, while the encoder, world model, and base controller remain fixed.

\subsection{AWM-Based Agent Rollout}
\label{sec:awm-agent}

\begin{figure*}[!t]
  \centering
  \includegraphics[width=\linewidth]{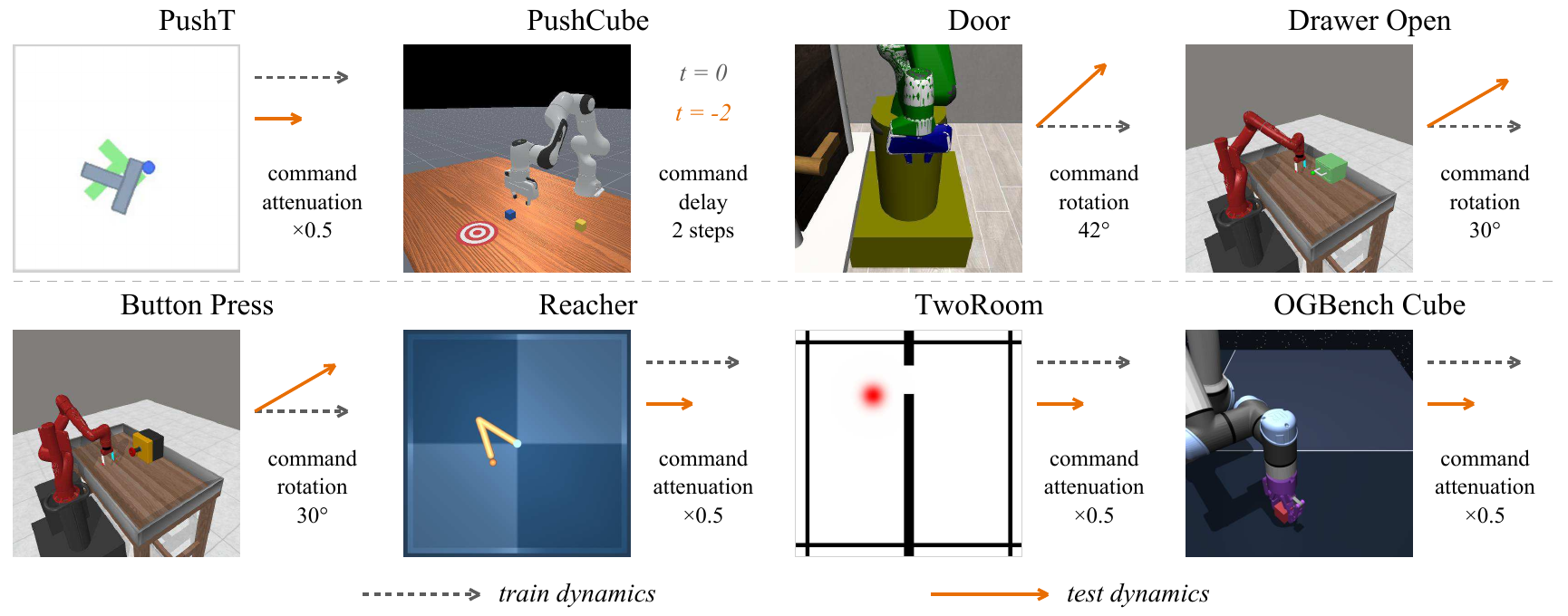}
  \caption{\textbf{Train- and test-time dynamics across eight control tasks.}
  Gray dashed arrows denote nominal training commands, while orange arrows illustrate the test-time dynamics shifts of attenuation, rotation, or actuation delay across eight tasks.}
  \label{fig:dynamics-shifts}
\end{figure*}

We first examine how shifted environment dynamics alter the task outcomes of alternative action sequences.
At decision step $t$, the AWM-based agent receives the encoded state $S_t$ and the goal observation $O_g$, and uses its base controller to propose an action sequence
\begin{equation}
 A_t\sim\pi_t(\,\cdot\mid S_t,O_g),
 \quad
 \mathbf a=(a_t,\ldots,a_m),
 \label{eq:sequence-sampling}
\end{equation}
where $\mathbf a$ denotes the sequence of actions generated from step $t$ to horizon $m$.
To attribute how shifted dynamics affect task outcomes, the agent generates $n$ alternative action branches at decision step $t$.

Within each branch, after executing an action, the resulting state is observed and reused to plan subsequent actions.
For alternative branch $k$, the executed trajectory under the test dynamics $D_{\mathrm{test}}$ is
\begin{equation}
 \tau^k
 =\operatorname{Execute}(S_t, \mathbf a^k;D_{\mathrm{test}}),
 \quad k=1,\ldots,n.
 \label{eq:closed-loop-execution}
\end{equation}
Crucially, all $n$ branches start from the same restored state $S_t$ with the same goal observation $O_g$ and test dynamics $D_{\mathrm{test}}$.
Each branch is evaluated upon episode termination so that all alternative action sequences receive directly comparable task outcomes.
State restoration is required only during this one-time acquisition phase, and Appendix~\ref{sec:app-ranking} analyzes the effect of approximate restoration.

\subsection{Causal Attribution}
\label{sec:causal-attribution}

Building on the causal dynamics model in Section~\ref{sec:causal-model}, we attribute the effect of shifted dynamics on action selection through counterfactual pairing.
For each executed trajectory $\tau^k$, we compare the trajectory against the goal observation $O_g$ to obtain its measured task outcome:
\begin{equation}
 Y^k=R(\tau^k,O_g),
 \qquad k=1,\ldots,n.
 \label{eq:executed-outcome}
\end{equation}
Here, $Y^k$ is a measured task outcome rather than a predicted state or a latent transition error.
Because all alternative branches are executed by the agent $\pi_t$ from the same restored state $S_t$ under $D_{\mathrm{test}}$, differencing their outcomes cancels initial-state variance and isolates the action effect.

We rank the alternative branches by their measured task outcomes and denote the better and worse members of an informative pair by $(\mathbf a^+,Y^+)$ and $(\mathbf a^-,Y^-)$, respectively.
The empirical causal contrast is
\begin{equation}
 \Delta Y=Y^+-Y^-.
 \label{eq:empirical-causal-contrast}
\end{equation}
In practice, binary tasks use terminal success as the primary outcome, combined with graded trajectory progress to preserve informative contrasts even when all branches fail to complete the task.

\subsection{Task-Oriented Adaptation}
\label{sec:task-adaptation}

We use these paired causal contrasts to train a lightweight action adapter.
Once trained, the adapter maps the current decision context to an action correction that assigns higher probability to sequences with better measured task outcomes, removing the need to re-execute alternative branches at future decisions.

From the $n$ executed branches, we form the candidate set $\mathcal A_t$ and preference pairs $\mathcal P_t$:
\begin{equation}
 \mathcal A_t
 =\left\{(\mathbf a^1,Y^1),\ldots,(\mathbf a^n,Y^n)\right\},
 \label{eq:candidate-outcome-set}
\end{equation}
{\small
\begin{equation}
 \mathcal P_t
 =\bigl\{(\mathbf a^+,\mathbf a^-):
 (\mathbf a^+,Y^+),(\mathbf a^-,Y^-)\!\in\!\mathcal A_t,
 \,Y^+\!>\!Y^-\bigr\},
 \label{eq:preference-pair-set}
\end{equation}
}
where $\mathbf a^+$ and $\mathbf a^-$ denote the preferred and dispreferred action sequences in each pair.
Taking $O_g$ as the goal reference, we define the pairwise probability-ratio causal loss~\cite{bradley1952rank} as
{\small
\begin{equation}
 \mathcal L_{\mathrm{causal}}
 =-\frac{1}{|\mathcal P_t|}\!\sum_{\mathcal P_t}
 \log\frac{
 \pi_t(\mathbf a^+\!\mid\! S_t,O_g)
 }{
 \pi_t(\mathbf a^+\!\mid\! S_t,O_g)+\pi_t(\mathbf a^-\!\mid\! S_t,O_g)
 }.
 \label{eq:causal-loss}
\end{equation}
}
This objective raises the relative probability of the better action sequence while preserving the action interface of the AWM-based agent.

The adapter is trained jointly with a task-preservation objective $\mathcal L_{\mathrm{task}}$ that keeps the pretrained agent stable:
\begin{equation}
 \mathcal L_{\mathrm{adapt}}
 =\mathcal L_{\mathrm{task}}
 +\lambda_{\mathrm{causal}}\mathcal L_{\mathrm{causal}},
 \label{eq:adapt-objective}
\end{equation}
where $\lambda_{\mathrm{causal}}$ balances causal adaptation against task preservation.
To apply Equation~\eqref{eq:causal-loss} smoothly across continuous action spaces of arbitrary dimension, we parameterize $\pi_t$ with a heavy-tailed Cauchy density centered at a Lie-group similarity operator $\mathrm{Sim}(d_a)$ and a zero-DC-gain temporal filter, restricted automatically to empirically excited action channels.
A zero-label gate trained on observable rescue-versus-harm contrasts and calibrated on held-out contexts determines when to apply the adapter, with full architectural and calibration details provided in Appendix~\ref{sec:app-implementation}.
At deployment time, the trained adapter predicts an action correction in one forward pass.

\section{Experiments}
\label{sec:experiments}

In this section, we conduct extensive experiments to evaluate the
effectiveness and robustness of PAIRS. Specifically, we aim to answer
the following research questions:
\begin{itemize}[leftmargin=1.4em,itemsep=1.5pt,topsep=2pt]
  \item \textbf{RQ1:} Does PAIRS recover shifted closed-loop success
  while preserving nominal performance?
  \item \textbf{RQ2:} Can stronger transition updates or
  inverse-dynamics grounding resolve the trade-off between shifted and
  nominal performance?
  \item \textbf{RQ3:} Why do paired task outcomes improve
  adaptation, and which components matter?
  \item \textbf{RQ4:} Does the learned adapter transfer zero-shot
  across planners and handle internal physics shifts?
\end{itemize}

\subsection{Experimental Setup}
\label{sec:exp-setup}

\paragraph{Tasks and Evaluation.}
We evaluate eight control tasks spanning 2D, 4D, and 7D
action spaces: PushT~\cite{chi2023diffusionpolicy}, ManiSkill
PushCube~\cite{tao2024maniskill3}, RoboSuite
Door~\cite{zhu2020robosuite}, MetaWorld Drawer Open and Button
Press~\cite{yu2019metaworld}, DMControl Reacher~\cite{tassa2018control},
LE-WM TwoRoom~\cite{lewm2026}, and OGBench Cube~\cite{park2025ogbench}.
Figure~\ref{fig:dynamics-shifts} illustrates the test-time dynamics
shifts, comprising command attenuation by $0.5\times$ on PushT, Reacher,
TwoRoom, and Cube, a two-command delay on PushCube, a $42^\circ$ action
rotation on Door, and $30^\circ$ rotations on Drawer and Button. Task goals,
observations, and action spaces remain fixed. Within each task, all
compared methods start from the same frozen LE-WM~\cite{lewm2026}
checkpoint and receding-horizon cross-entropy method planner, denoted
CEM, and are evaluated on identical held-out initial states, using 50
episodes on PushT, 30 on PushCube, Reacher, TwoRoom, and Cube, and 20 on
Door, Drawer, and Button. For every adapted method, we report final-step success rates
averaged across three training seeds. Implementation details appear in
Appendix~\ref{sec:app-implementation}.

\paragraph{Baseline Models.}
We compare PAIRS against four baseline families under the shared base
planner. \textbf{Frozen / LE-WM}~\cite{lewm2026} performs no test-time
adaptation. For prediction-based adaptation, \textbf{AdaJEPA}~\cite{adajepa2026}
updates the latent projector online from factual transitions and is
ported to the shared LE-WM backbone. \textbf{OpTTA}~\cite{mete2026optta}
adds a planning-aware optimistic term to online test-time updates.
\textbf{Factual FT} fine-tunes a predictor adapter on the same execution
pool as PAIRS, and \textbf{Do-JEPA-P}~\cite{resani2026dojepa} incorporates paired
action-effect prediction supervision. For inverse-dynamics grounding,
\textbf{Latent SysID}~\cite{soni2026sandwich} fits an input-space action
residual and inverts it at control time, while
\textbf{GAT}~\cite{hanna2017gat,desai2020garat} learns an action
grounding transformation from environment transitions. Finally, for
action-space adaptation without hidden regime labels,
\textbf{RWR}~\cite{peters2007rwr} and \textbf{Best-of-N BC}, short for
Best-of-N behavioral cloning, train the exact same continuous action
adapter on the exact same mixed execution pool as PAIRS. We also
evaluate zero-shot transfer to the object-centric
\textbf{C-JEPA}~\cite{causaljepa2026} planner.

\begin{table*}[t]
\centering\small
\caption{\textbf{Closed-loop task success under dynamics shifts across eight control tasks.}
All methods share the frozen LE-WM~\cite{lewm2026} backbone and matched initial states, evaluated by final-step success rates in percent averaged over three seeds.
Avg.\ weights all eight tasks equally, $\Delta$ shows PAIRS minus Frozen in percentage points, and matched nominal results appear in Table~\ref{tab:nominal}.}
\label{tab:main}
\label{tab:adaptation-target}
\renewcommand{\arraystretch}{1.15}\setlength{\tabcolsep}{3.5pt}
\begin{tabularx}{\textwidth}{@{}l*{9}{>{\centering\arraybackslash}X}@{}}\toprule
\rowcolor{tablegray} Method & PushT & PushCube & Door & Drawer & Button & Reacher & TwoRoom & Cube & \textbf{Avg.} \\
\midrule
Frozen / LE-WM~\cite{lewm2026} & 10.0 & \textbf{93.3} & \textbf{90.0} & 15.0 & 0.0 & 26.7 & 46.7 & 66.7 & 43.5 \\
\midrule
\multicolumn{10}{@{}l}{\textit{Prediction-based world-model adaptation}} \\
AdaJEPA~\cite{adajepa2026} & 6.0 & 86.7 & \textbf{90.0} & 10.0 & 0.0 & 20.0 & 46.7 & \textbf{73.3} & 41.6 \\
Factual FT & 8.7 & \textbf{93.3} & 83.3 & 15.0 & 0.0 & 24.4 & 46.7 & 70.0 & 42.7 \\
Do-JEPA-P~\cite{resani2026dojepa} & 12.0 & \textbf{93.3} & 81.7 & 15.0 & 0.0 & 22.2 & 47.8 & 68.9 & 42.6 \\
OpTTA~\cite{mete2026optta} & 30.0 & 90.0 & \textbf{90.0} & 15.0 & 0.0 & 20.0 & 53.3 & \textbf{73.3} & 46.5 \\
\midrule
\multicolumn{10}{@{}l}{\textit{Action-space adaptation using the same execution pool and continuous adapter without regime labels}} \\
RWR~\cite{peters2007rwr} & 36.7 & 78.9 & 83.3 & 40.0 & 25.0 & 32.2 & 47.8 & 68.9 & 51.6 \\
Best-of-N BC & 46.7 & 87.8 & 86.7 & 46.7 & 21.7 & \textbf{36.7} & 46.7 & 66.7 & 54.9 \\
\rowcolor{dopplerteal} \textbf{PAIRS} & \textbf{66.7} & \textbf{93.3} & \textbf{90.0} & \textbf{80.0} & \textbf{56.7} & 32.2 & \textbf{65.6} & 72.2 & \textbf{69.6} \\
$\Delta$ vs.\ Frozen & \textcolor{green!45!black}{\textbf{+56.7}} & +0.0 & +0.0 & \textcolor{green!45!black}{\textbf{+65.0}} & \textcolor{green!45!black}{\textbf{+56.7}} & \textcolor{green!45!black}{\textbf{+5.5}} & \textcolor{green!45!black}{\textbf{+18.9}} & \textcolor{green!45!black}{\textbf{+5.5}} & \textcolor{green!45!black}{\textbf{+26.1}} \\
\bottomrule
\end{tabularx}
\end{table*}

\begin{figure*}[t]
\centering
\includegraphics[width=\textwidth]{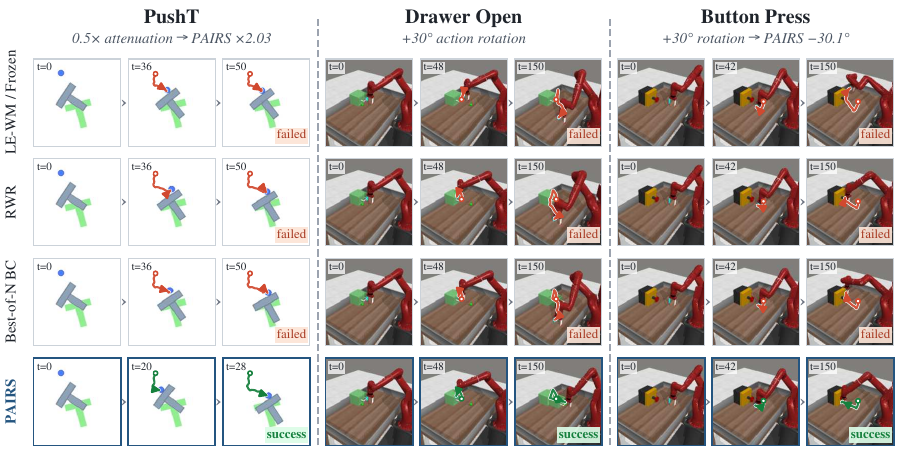}
\caption{\textbf{Closed-loop rollouts under dynamics shifts.}
Matched-start trajectories comparing Frozen / LE-WM~\cite{lewm2026},
RWR~\cite{peters2007rwr}, Best-of-N BC, and PAIRS on PushT, Drawer Open,
and Button Press. On-frame arrows trace executed end-effector motion in
terracotta for failed baselines and green for PAIRS. Remaining tasks
appear in Appendix~\ref{sec:app-videos}.}
\label{fig:same-start-rollouts}
\end{figure*}

\subsection{Main Results Across Eight Tasks}
\label{sec:main-result}

\paragraph{Closed-loop recovery under dynamics shifts.}
To answer \textbf{RQ1}, we evaluate closed-loop task recovery across
adaptation families in Table~\ref{tab:main}. Because the frozen LE-WM~\cite{lewm2026} planner operates in a
receding-horizon model predictive control loop, online replanning already
absorbs mild shifts
on PushCube and Door, but degrades sharply when attenuation or rotation
prevents sustained contact or target alignment on PushT, Drawer, Button,
and Reacher. Prediction-based world-model updates such as
AdaJEPA~\cite{adajepa2026}, Factual FT, and
Do-JEPA-P~\cite{resani2026dojepa} yield little average improvement over
Frozen. Even planning-aware OpTTA~\cite{mete2026optta} recovers only
modest gains overall and remains completely unable to solve 4D Button.
Adapting directly in action space via RWR~\cite{peters2007rwr} and
Best-of-N BC recovers substantially more shifted performance on severe
shifts, yet lacks calibrated protection on already-strong tasks. Finally, PAIRS achieves the best or tied-best shifted success on
six of the eight control tasks and raises the eight-task average to
$69.6\%$, with the largest margins on severe attenuation and rotation
shifts where prediction baselines stall. Comparing against same-pool
offline baselines and matched-budget OpTTA in Appendix
Table~\ref{tab:app-full-baselines} confirms that this gain comes from
paired counterfactual attribution rather than extra environment data. On
the two remaining tasks,
PAIRS stays within a single episode of the top prediction baseline on
Cube and trails Best-of-N BC slightly on Reacher while avoiding its
steep nominal degradation.

\paragraph{Nominal preservation and qualitative rollouts.}
Appendix Table~\ref{tab:nominal} evaluates the same trained checkpoints
under unchanged nominal dynamics. Whereas OpTTA~\cite{mete2026optta}, RWR~\cite{peters2007rwr}, and
Best-of-N BC incur pronounced nominal degradation on tasks such as
Drawer or Reacher, PAIRS retains an eight-task nominal average of
$78.3\%$, within $0.9$ percentage points of Frozen, with zero nominal
drop on six of the eight tasks. This
stability follows directly from calibrated gating: whenever base
control is already reliable or dynamics remain nominal, the learned
gate leaves the frozen action unchanged rather than injecting spurious
corrections. Figure~\ref{fig:same-start-rollouts} shows representative
rollouts from matched initial states, illustrating how PAIRS restores
effective contact and goal alignment where prediction-adapted models
fail.

\subsection{Adaptation vs.\ Preservation Trade-off}
\label{sec:shift-robustness}

To answer \textbf{RQ2}, we examine whether stronger transition updates or
explicit inverse-dynamics grounding resolve the trade-off between shifted
recovery and nominal preservation on PushT and 4D Button.

\begin{figure}[t]
\centering
\includegraphics[width=\columnwidth]{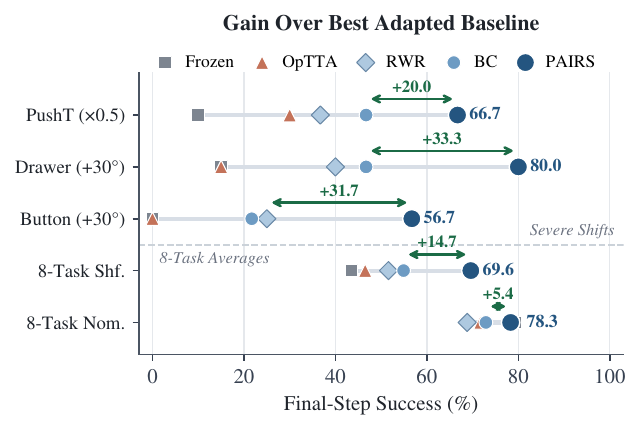}
\caption{\textbf{Performance on severe shifts and eight-task averages.}
Final-step success rates in percent averaged across three seeds on the
hardest attenuation and rotation shifts at the top and eight-task shifted
and nominal averages at the bottom. Green arrows mark the margin of PAIRS
over the top adapted baseline.}
\label{fig:comprehensive-baselines}
\end{figure}

\begin{table}[t]
\centering\small
\caption{\textbf{Adaptation--preservation trade-off on PushT and Button.}
Final-step success rates in percent under shifted, denoted Shf., and nominal, denoted Nom., dynamics comparing transition-update baselines, inverse-dynamics grounding, and PAIRS.
Avg.\ weights all four columns equally, and additional variants and oracles appear in Table~\ref{tab:app-full-baselines}.}
\label{tab:sota-ttt-sysid}
\renewcommand{\arraystretch}{1.14}\setlength{\tabcolsep}{3.0pt}
\begin{tabularx}{\columnwidth}{@{}Xccccc@{}}\toprule
\rowcolor{tablegray} & \multicolumn{2}{c}{\textbf{PushT}} & \multicolumn{2}{c}{\textbf{Button}} & \\
\cmidrule(lr){2-3}\cmidrule(lr){4-5}
\rowcolor{tablegray} Method & Shf. & Nom. & Shf. & Nom. & \textbf{Avg.} \\
\midrule
Frozen / LE-WM~\cite{lewm2026} & 10.0 & \textbf{74.0} & 0.0 & \textbf{95.0} & 44.8 \\
AdaJEPA~\cite{adajepa2026} & 6.0 & 58.0 & 0.0 & 90.0 & 38.5 \\
OpTTA~\cite{mete2026optta} & 30.0 & 60.0 & 0.0 & \textbf{95.0} & 46.3 \\
Latent SysID~\cite{soni2026sandwich} & 48.0 & 38.0 & 0.0 & 0.0 & 21.5 \\
GAT~\cite{hanna2017gat,desai2020garat} & 14.0 & 24.0 & 25.0 & 10.0 & 18.3 \\
\rowcolor{dopplerteal} \textbf{PAIRS} & \textbf{66.7} & 69.3 & \textbf{56.7} & \textbf{95.0} & \textbf{71.9} \\
\bottomrule
\end{tabularx}
\end{table}

\paragraph{Prediction updates suffer from objective mismatch.}
Table~\ref{tab:sota-ttt-sysid}, Figure~\ref{fig:pareto-teaser}, and
Figure~\ref{fig:comprehensive-baselines} compare test-time prediction
updates against action-space adaptation. Online projector updates in
AdaJEPA~\cite{adajepa2026} and planning-aware updates in
OpTTA~\cite{mete2026optta} partially lift shifted PushT success, yet
degrade nominal performance and still stall at zero on 4D Button.
As shown in Appendix Table~\ref{tab:app-full-baselines}, stronger
persistent-replay and unregularized prediction fine-tuning variants
lower transition error without recovering closed-loop control, while
worsening nominal forgetting. These results reflect a core objective
mismatch~\cite{lambert2020objective}: reducing transition error alone
does not guarantee better closed-loop planning.

\paragraph{Inverse-dynamics grounding is fragile in higher dimensions.}
Learning an input-space action residual and inverting it in Latent
SysID~\cite{soni2026sandwich} partially recovers 2D PushT at the expense
of severe nominal forgetting, and collapses entirely on 4D Button due to
ill-conditioned matrix inversion, as detailed in Appendix
Table~\ref{tab:app-conditioning-drawer}. Classic action grounding via
GAT~\cite{hanna2017gat,desai2020garat} recovers partial success on
shifted Button, yet compounds one-step inverse-model errors on PushT and
heavily degrades nominal control. As reported in Appendix
Table~\ref{tab:app-full-baselines}, even shifted-only oracle variants
that assume access to hidden regime labels fail to resolve this
trade-off. In contrast, PAIRS learns well-conditioned action corrections
directly from executed outcomes and sits alone in the high-recovery,
low-forgetting region of Figure~\ref{fig:pareto-teaser}.

\subsection{Why Paired Executed Outcomes Work}
\label{sec:adaptation-target}

\begin{table}[t]
\centering\small
\caption{\textbf{Ablation study on PushT.}
Final-step success rates in percent averaged over three seeds on the same execution pool, isolating action--outcome correspondence, within-context pairing, and calibrated gating.
Avg.\ weights nominal and shifted equally.}
\label{tab:correspondence}
\setlength{\tabcolsep}{3.5pt}\renewcommand{\arraystretch}{1.14}
\begin{tabularx}{\columnwidth}{@{}Xccc@{}}\toprule
\rowcolor{tablegray} Variant & Nom. & Shf. & \textbf{Avg.} \\\midrule
w/o Action--Outcome Pairing: Shuffled & \textbf{74.7} & 12.7 & 43.7 \\
w/o Within-Context Pairing: RWR~\cite{peters2007rwr} & 73.3 & 36.7 & 55.0 \\
w/o Within-Context Pairing: Best-of-N BC & \textbf{74.7} & 46.7 & 60.7 \\
w/o Calibrated Gate & \textbf{74.7} & 54.7 & 64.7 \\
\rowcolor{dopplerteal} \textbf{PAIRS, Full} & 69.3 & \textbf{66.7} & \textbf{68.0} \\
\bottomrule
\end{tabularx}
\end{table}

\paragraph{Component ablations on PushT.}
To answer \textbf{RQ3}, Table~\ref{tab:correspondence} isolates each
component of PAIRS on PushT using the exact same execution pool. First,
shuffling action--outcome pairs while preserving identical marginal
distributions collapses shifted recovery to $12.7\%$, showing that
gains depend on genuine action--outcome correspondence rather than
distribution matching. Second, removing within-context comparison via
unpaired RWR~\cite{peters2007rwr} or Best-of-N BC leaves substantial
gaps at $36.7\%$ and $46.7\%$, because unpaired learners conflate
initial-state difficulty with action quality. Because RWR, Best-of-N BC,
and Shuffled share the exact same continuous $\mathrm{Sim}(d_a)$ adapter
architecture, these gaps confirm that the gains stem from paired causal
attribution rather than adapter structure. Extended baseline
comparisons appear in Appendix~\ref{sec:app-extended-baselines}. Third,
removing calibrated gating drops shifted success to $54.7\%$. In
addition, replacing executed outcomes with imagined 5-step world-model
rollouts reduces shifted success from $32.4\%$ to $24.7\%$ across three
independent collections, as detailed in Appendix~\ref{sec:app-outcome-source},
confirming the value of real execution feedback under shifted dynamics.
Inspecting the learned adapters further shows that PAIRS recovers
near-exact physical inverses without dynamics labels, learning a
$2.03\times$ scale correction under $0.5\times$ PushT attenuation and a
$-30.1^\circ$ rotation under $+30^\circ$ Button rotation.

\subsection{Cross-Planner Transfer and Physics Shifts}
\label{sec:reuse}

\begin{table}[t]
\centering\small
\caption{\textbf{Zero-shot cross-planner transfer on PushT.}
Final-step success rates in percent when an action adapter trained with
LE-WM~\cite{lewm2026} is applied directly to the object-centric
C-JEPA~\cite{causaljepa2026} planner across three independent
collections without retraining.}
\label{tab:planner-transfer}
\setlength{\tabcolsep}{3pt}\renewcommand{\arraystretch}{1.12}
\begin{tabularx}{\columnwidth}{l*{4}{>{\centering\arraybackslash}X}}\toprule
\rowcolor{tablegray} & \multicolumn{3}{c}{Acquisition collection} & \\
\rowcolor{tablegray} Planner & 1 & 2 & 3 & Avg. \\\midrule
C-JEPA & 26.0 & 22.0 & 22.0 & 23.3 \\
\rowcolor{dopplerteal} \textbf{C-JEPA + PAIRS} & \textbf{54.0} & \textbf{42.0} & \textbf{56.0} & \textbf{50.7} \\
\bottomrule\end{tabularx}
\end{table}

\paragraph{Zero-shot transfer across world-model architectures.}
To answer \textbf{RQ4}, we test whether a learned action adapter transfers
zero-shot across distinct world-model architectures. Because PAIRS
isolates its correction at the shared action interface rather than
modifying latent predictor weights, an adapter trained with the
patch-based LE-WM~\cite{lewm2026} transfers directly to the
object-centric C-JEPA~\cite{causaljepa2026} planner without retraining
or additional executions. As shown in Table~\ref{tab:planner-transfer},
this transfer more than doubles shifted PushT success across all three
collections.

\paragraph{Internal physics shifts.}
Finally, we evaluate internal Pymunk physics shifts on PushT without
modifying the action vector, with full results in Appendix
Table~\ref{tab:app-internal-physics}. Under sluggish plant impedance and
increased object mass, the frozen planner nearly collapses, whereas
PAIRS recovers closed-loop control comparable to
OpTTA~\cite{mete2026optta} while preserving substantially higher nominal
performance. Candidate coverage and acquisition cost analyses are
deferred to Appendices~\ref{sec:app-candidate-support}
and~\ref{sec:app-cost}.

\section{Conclusion}
\label{sec:conclusion}

We presented \textbf{PAIRS} for test-time adaptation of AWM-based agents under dynamics shifts.
Grounded in the potential outcomes framework, PAIRS executes alternative action sequences from the same restored decision context to obtain \emph{executed counterfactual supervision}.
Pairwise preferences derived from these measured task outcomes train a lightweight action adapter with a calibrated gate while keeping the pretrained world model and base controller fixed.
Across eight control tasks, PAIRS reaches $69.6\%$ average final-step success under shifted dynamics and $78.3\%$ under nominal dynamics, outperforming the frozen baseline by $26.1$ percentage points and exceeding same-pool Factual FT and Do-JEPA-P~\cite{resani2026dojepa} updates by $26.9$ and $27.0$ percentage points, respectively.
Controlled ablations verify the importance of preserving action--outcome correspondence, using measured task outcomes, and calibrating the gate, while cross-planner experiments confirm zero-shot transfer from LE-WM~\cite{lewm2026} to C-JEPA~\cite{causaljepa2026} without retraining.
The current formulation relies on restorable decision contexts and informative candidate actions. Extending acquisition to imperfect resets and step-wise gating for contact-gated shifts remain promising future directions.

\bibliographystyle{ieeenat_fullname}
\bibliography{main}
\clearpage
\appendix
\setcounter{figure}{0}\setcounter{table}{0}\setcounter{equation}{0}
\setcounter{proposition}{0}
\renewcommand{\thefigure}{S\arabic{figure}}
\renewcommand{\thetable}{S\arabic{table}}
\renewcommand{\theequation}{S\arabic{equation}}
\renewcommand{\theHfigure}{appendix.\arabic{figure}}
\renewcommand{\theHtable}{appendix.\arabic{table}}
\renewcommand{\theHequation}{appendix.\arabic{equation}}
\setcounter{dbltopnumber}{2}
\renewcommand{\dblfloatpagefraction}{.90}
This appendix provides notation and theoretical analysis in Appendix~A,
further analyses of task outcomes and reuse in Appendix~B, implementation
details in Appendix~C, and qualitative results and a video guide in Appendix~D.
\section{Notation and Theoretical Analysis}
\label{sec:app-theory}

We analyze the paired task outcomes defined in
Section~\ref{sec:causal-attribution} and their use in the adaptation
objective of Section~\ref{sec:task-adaptation}.

\subsection{Notation}

Table~\ref{tab:app-notation} summarizes the notation. The $n$ candidate
branches are $\mathbf a^k$, their measured outcomes are $Y^k$,
$\mathcal C_t$ is the causal contrast set in
Equation~\eqref{eq:counterfactual-attribution-set}, and
$\mathcal P_t$ is the set of strictly ordered action pairs in
Equation~\eqref{eq:preference-pair-set}. We use $O_g$ throughout for the
goal observation. The candidate-set study also denotes its
candidate count by $K$.

Equation~\eqref{eq:counterfactual-attribution-set} expresses attribution
through outcome contrasts $\mathcal C_t$, while
Equation~\eqref{eq:preference-pair-set} represents informative comparisons
as ordered action pairs $\mathcal P_t$ for adaptation, where the sign of
the measured contrast $\Delta Y = Y^+ - Y^-$ determines the ordering.

\begin{table}[!ht]
\centering\small
\caption{\textbf{Notation for paired task outcomes and adaptation.}}
\label{tab:app-notation}
\setlength{\tabcolsep}{3pt}
\begin{tabularx}{\columnwidth}{l>{\raggedright\arraybackslash}X}\toprule
\rowcolor{tablegray} Symbol & Meaning \\\midrule
$O_t,O_g$ & Current and goal observations \\
$E_\eta,S_t$ & Encoder and encoded state $S_t=E_\eta(O_t)$ \\
$D_{\rm train},D_{\rm test}$ & Training and fixed test dynamics \\
$F_\phi,P_{t+1}$ & Predictor and prediction $F_\phi(S_t,A_t)$ \\
$\pi_t,A_t$ & Agent policy and selected action \\
$\mathbf a^k,\tau^k,Y^k$ & Candidate branch, trajectory, and task outcome \\
$R$ & Task evaluator, $Y^k=R(\tau^k,O_g)$ \\
$\mathcal A_t,\mathcal C_t,\mathcal P_t$ & Candidate, contrast, and preference sets \\
$\Delta Y$ & Measured outcome contrast $Y^+-Y^-$ \\
$\mathcal L_{\rm task},\mathcal L_{\rm causal}$ & Task-preservation and paired preference losses \\
$\lambda_{\rm causal}$ & Preference-loss weight in $\mathcal L_{\rm adapt}$ \\
\midrule
$x_t$ & Complete restorable decision context \\
$\mu_t(\mathbf a^k)$ & Conditional mean task outcome \\
$\Delta_t^{ij}$ & Mean contrast between candidates $i,j$ \\
$n$ & Number of candidate action branches \\
$\rho,L$ & Restoration bound and local Lipschitz constant \\
$\epsilon_{\rm obs},\epsilon$ & Outcome-noise bound and total measurement-error bound \\
\bottomrule\end{tabularx}
\end{table}

\subsection{Paired outcome identification}
\label{sec:app-identification}

Fix a decision time $t$, goal $O_g$, and test dynamics $D_{\rm test}$.
The restorable context $x_t$ comprises the physical state and the
controller history and buffers required to reproduce that decision.
The encoded observation is $S_t=E_\eta(O_t)$. Each candidate
$\mathbf a^k$ specifies an alternative action branch with a fixed
continuation rule, where commands may be replanned from subsequent observations
within the branch, as in Section~\ref{sec:awm-agent}.
The measured result is $Y^k=R(\tau^k,O_g)$, and its conditional mean is
$\mu_t(\mathbf a^k)=\mathbb E[Y^k\mid x_t,\mathbf a^k]$.

Under exact restoration~\cite{rubin1974potential,holland1986,pearl2009causality}, we write
\begin{equation}
Y^k=b(x_t)+r(x_t,\mathbf a^k)+\varepsilon^k,
\quad\mathbb E[\varepsilon^k\mid x_t,\mathbf a^k]=0.
\end{equation}
Here $b$ is the context-dependent baseline and $r$ is the branch-dependent
contribution. The shared baseline cancels in a paired comparison:
\begin{equation}
\Delta_t^{ij}:=\mu_t(\mathbf a^i)-\mu_t(\mathbf a^j)
=r(x_t,\mathbf a^i)-r(x_t,\mathbf a^j).
\label{eq:app-identification}
\end{equation}
Linearity of expectation gives
\begin{equation}
\mathbb E[Y^i-Y^j\mid x_t,\mathbf a^i,\mathbf a^j]=\Delta_t^{ij},
\end{equation}
provided the paired execution preserves the outcome marginal of each candidate.
Independence between the two outcomes is not required. Conditional on the
fixed context and candidates, their contrast variance is
\begin{equation}
\operatorname{Var}(Y^i-Y^j)=
\sigma_i^2+\sigma_j^2-2\operatorname{Cov}(Y^i,Y^j).
\end{equation}
Positive covariance reduces contrast variance. The observed contrast
$\Delta Y=Y^+-Y^-$ determines which executed branch is preferred.

\subsection{Restoration error and action ranking}
\label{sec:app-ranking}

Suppose candidate $k$ is executed from a restored context $x_{t,k}$ with
$d(x_{t,k},x_t)\leq\rho$. Let $\mu(\mathbf a;x)$ denote the conditional
mean at context $x$, so $\mu_t(\mathbf a)=\mu(\mathbf a;x_t)$.
Assume the local regularity condition
$|\mu(\mathbf a^k;x_{t,k})-\mu_t(\mathbf a^k)|\leq L\rho$.
The triangle inequality gives
\begin{equation}
\left|\mathbb E[Y^i-Y^j]-\Delta_t^{ij}\right|
\leq 2L\rho.
\label{eq:app-restoration-bias}
\end{equation}
The same bound holds under randomly restored configurations satisfying
the distance bound almost surely.
\begin{table*}[t]
\centering\small
\caption{\textbf{Nominal-dynamics preservation across all eight control tasks.}
Final-step success rates in percent under unchanged nominal dynamics using the same test episodes and trained checkpoints as Table~\ref{tab:main}.
Avg.\ weights all eight tasks equally, and $\Delta$ compares PAIRS against Best-of-N BC.}
\label{tab:nominal}
\renewcommand{\arraystretch}{1.14}\setlength{\tabcolsep}{3.5pt}
\begin{tabularx}{\textwidth}{@{}l*{9}{>{\centering\arraybackslash}X}@{}}\toprule
\rowcolor{tablegray} Method & PushT & PushCube & Door & Drawer & Button & Reacher & TwoRoom & Cube & \textbf{Avg.} \\
\midrule
Frozen / LE-WM~\cite{lewm2026} & 74.0 & \textbf{93.3} & \textbf{85.0} & 70.0 & \textbf{95.0} & 73.3 & 70.0 & 73.3 & \textbf{79.2} \\
\midrule
\multicolumn{10}{@{}l}{\textit{Prediction-based world-model adaptation}} \\
AdaJEPA~\cite{adajepa2026} & 58.0 & 86.7 & \textbf{85.0} & 60.0 & 90.0 & \textbf{76.7} & 73.3 & 70.0 & 75.0 \\
Factual FT & 73.3 & \textbf{93.3} & 80.0 & 70.0 & 93.3 & 71.1 & 70.0 & 73.3 & 78.1 \\
Do-JEPA-P~\cite{resani2026dojepa} & \textbf{75.3} & \textbf{93.3} & 80.0 & 68.3 & \textbf{95.0} & 68.9 & 71.1 & \textbf{75.6} & 78.4 \\
OpTTA~\cite{mete2026optta} & 60.0 & 90.0 & 70.0 & \textbf{95.0} & \textbf{95.0} & 23.3 & 66.7 & 73.3 & 71.7 \\
\midrule
\multicolumn{10}{@{}l}{\textit{Action-space adaptation using the same execution pool and continuous adapter without regime labels}} \\
RWR~\cite{peters2007rwr} & 73.3 & 76.7 & 66.7 & 30.0 & \textbf{95.0} & 61.1 & \textbf{74.4} & 73.3 & 68.8 \\
Best-of-N BC & 74.7 & 88.9 & 83.3 & 31.7 & 90.0 & 68.9 & 72.2 & 73.3 & 72.9 \\
\rowcolor{dopplerteal} \textbf{PAIRS} & 69.3 & \textbf{93.3} & \textbf{85.0} & 63.3 & \textbf{95.0} & 74.4 & 72.2 & 73.3 & 78.3 \\
$\Delta$ vs.\ Best-of-N BC & $-$5.4 & \textcolor{green!45!black}{+4.4} & \textcolor{green!45!black}{+1.7} & \textcolor{green!45!black}{\textbf{+31.6}} & \textcolor{green!45!black}{+5.0} & \textcolor{green!45!black}{+5.5} & +0.0 & +0.0 & \textcolor{green!45!black}{\textbf{+5.4}} \\
\bottomrule
\end{tabularx}
\end{table*}

On an event where each measured outcome differs from its restored-context
mean by at most $\epsilon_{\rm obs}$, restoration and measurement errors
combine as
\begin{equation}
\max_{1\leq k\leq n}|Y^k-\mu_t(\mathbf a^k)|
\leq L\rho+\epsilon_{\rm obs}=: \epsilon.
\label{eq:app-uniform}
\end{equation}
Here $\epsilon_{\rm obs}$ bounds measurement noise on this event.

\begin{proposition}[Selection from paired task outcomes]
\label{prop:app-selection}
Let $\mathbf a^\star$ maximize $\mu_t$ over the $n$ candidates and let
$\widehat{\mathbf a}=\mathbf a^{\widehat k}$, where
$\widehat k\in\operatorname*{arg\,max}_k Y^k$. On the event in
Eq.~\eqref{eq:app-uniform},
\begin{equation}
\mu_t(\mathbf a^\star)-\mu_t(\widehat{\mathbf a})
\leq 2(L\rho+\epsilon_{\rm obs}).
\end{equation}
\end{proposition}
\begin{proof}
Let $k^\star$ index $\mathbf a^\star$. Then
\begin{align}
\mu_t(\mathbf a^\star)-\mu_t(\widehat{\mathbf a})
&=\mu_t(\mathbf a^\star)-Y^{k^\star}\notag\\
&\quad+Y^{k^\star}-Y^{\widehat k}\notag\\
&\quad+Y^{\widehat k}-\mu_t(\widehat{\mathbf a})
\leq2\epsilon.
\end{align}
Measured-outcome maximization makes the middle term nonpositive, and each
remaining term is at most $\epsilon$.
\end{proof}

\paragraph{Preference ordering.}
On the same event, a mean gap
$\mu_t(\mathbf a^i)-\mu_t(\mathbf a^j)>2\epsilon$ implies $Y^i>Y^j$.
Thus sufficiently accurate paired measurements provide correctly ordered
action pairs for $\mathcal P_t$ and the preference objective in
Eq.~\ref{eq:causal-loss}. The resulting guarantee bounds selection error within the measured
candidate set. Held-out-start evaluations assess adapter reuse.

\section{Further Analysis of Adaptation}
\label{sec:app-diagnostics}

\subsection{Nominal-task performance}
\label{sec:app-nominal}
Table~\ref{tab:nominal} evaluates whether PAIRS preserves task performance
under unchanged dynamics. PAIRS achieves $78.3\%$ average success,
compared with $79.2\%$ for Frozen. Together with the shifted-dynamics
results in Table~\ref{tab:main}, this comparison shows that the average
adaptation gain is accompanied by a small change in nominal performance.

\subsection{Additional PushT dynamics shifts}
\label{sec:app-additional-shifts}
Sections~\ref{sec:app-additional-shifts}--\ref{sec:app-candidate-support}
report auxiliary diagnostic studies on PushT~\cite{chi2023diffusionpolicy}
using separate rotation and short-horizon protocols, distinct from the
primary $0.5\times$ attenuation benchmark in Table~\ref{tab:main}.
Under $\pm 30^\circ$ command rotation across three independent collections
with 150 evaluations per collection using the angular-correction adapter,
PAIRS improves over Frozen from $23.8\%$ to $54.0\%$, a gain of $+30.2$ pp.
Under $0.5\times$ command attenuation in Table~\ref{tab:main}, PAIRS
improves from $10.0\%$ to $66.7\%$, a gain of $+56.7$ pp. Thus paired action
attribution recovers control under both directional and magnitude shifts.

\subsection{Independent acquisition and transfer protocol}
\label{sec:app-reuse-details}
The candidate-support and transfer results use a separate
PushT~\cite{chi2023diffusionpolicy} acquisition study with three
independent collections. Each collection schedules 64 contexts, seven
candidate branches, and one repeated reference branch per context,
retaining 64, 62, and 64 valid contexts, respectively. Each acquisition
repeat supplies a separate supervision pool, distinct from fitting seeds
that share one pool. Across the three independent rotation collections
with 150 matched evaluations per collection, PAIRS reaches $54.0\%$ average
success with per-collection rates of $56.7\%$, $44.7\%$, and $60.7\%$.
By comparison, Frozen LE-WM~\cite{lewm2026} averages $23.8\%$ across
$27.3\%$, $18.0\%$, and $26.0\%$, Unpaired averages $25.8\%$ across
$28.7\%$, $23.3\%$, and $25.3\%$, and Shuffled averages $26.2\%$ across
$29.3\%$, $21.3\%$, and $28.0\%$. For C-JEPA~\cite{causaljepa2026}
transfer in Table~\ref{tab:planner-transfer} with 50 matched evaluations
per collection, the receiving planner uses the fixed PAIRS adapter without
retraining or additional executions.

\subsection{Preferences before task completion}
\label{sec:app-progress-preferences}
We examine whether PAIRS can obtain preferences when every candidate
fails to complete the task. Across the three PushT~\cite{chi2023diffusionpolicy}
collections totaling $190$ retained contexts, all seven candidates fail
in $29$ contexts, distributed as $8$, $9$, and $12$ per collection, yet
$23$ of these contexts, distributed as $7$, $8$, and $8$, still retain at
least one strict preference after ranking and tie handling. Graded
progress distinguishes how far unsuccessful candidates advance the task,
allowing PAIRS to extract informative comparisons without requiring a
successful branch per context.

\subsection{Outcome-source comparison protocol}
\label{sec:app-outcome-source}
The measured-versus-imagined comparison in
Section~\ref{sec:adaptation-target}, which yields $24.7\%$ imagined
versus $32.4\%$ measured for a $+7.8$ percentage point gain, uses three
independent PushT~\cite{chi2023diffusionpolicy} acquisition collections.
Candidate commands, adapter architecture, fitting groups, and optimization
are fixed. Imagined outcomes use the endpoint of the frozen predictor
after five commands, whereas measured outcomes encode the observed
endpoint of the same commands under the same goal embedding and
relative-rank construction. The collections retain 63, 62, and 63 valid
groups, with 150 matched evaluations per collection.

\subsection{Increasing search versus learning a correction}
We compare PAIRS against expanded planning search on the same 450
PushT~\cite{chi2023diffusionpolicy} starts. Increasing CEM to 1,200
samples and 120 elites raises frozen LE-WM~\cite{lewm2026} success only
from $23.8\%$ to $27.3\%$, whereas PAIRS reaches $54.0\%$. Expanding search still ranks proposals under the frozen objective,
whereas PAIRS learns action corrections from observed outcomes.

\subsection{Candidate coverage}
\label{sec:app-candidate-support}
Varying candidate support in the independent
PushT~\cite{chi2023diffusionpolicy} study shows steady gains from wider
outcome contrasts: expanding the candidate set from $K{=}2$ to $K{=}4$
and $K{=}7$ raises the gain over Frozen from $+14.7$ pp to $+29.6$ pp
and $+33.3$ pp, respectively. Each subset reuses the same acquired pool,
so no new executions are collected for the subset comparison and the
full acquisition cost is retained.

\begin{table}[t]\centering\small
\caption{\textbf{Executed acquisition interactions.} Actual archived branch counts and physical steps, including repeated reference branches. The last column is acquisition steps amortized over 100 deployment episodes.}
\label{tab:app-cost}
\setlength{\tabcolsep}{2pt}\renewcommand{\arraystretch}{1.12}
\begin{tabularx}{\columnwidth}{c*{3}{>{\centering\arraybackslash}X}}\toprule
\rowcolor{tablegray} Task & Branches & Steps & Steps / 100 \\\midrule
PushT~\cite{chi2023diffusionpolicy} & 4,800 & 205,704 & 2,057.0 \\
PushCube~\cite{tao2024maniskill3} & 1,344 & 40,275 & 402.8 \\
Door~\cite{zhu2020robosuite} & 2,880 & 230,400 & 2,304.0 \\
Drawer~\cite{yu2019metaworld} & 960 & 144,000 & 1,440.0 \\
Button~\cite{yu2019metaworld} & 800 & 120,000 & 1,200.0 \\
Reacher~\cite{tassa2018control} & 4,800 & 195,895 & 1,959.0 \\
TwoRoom~\cite{lewm2026} & 4,800 & 140,098 & 1,401.0 \\
OGBench Cube~\cite{park2025ogbench} & 4,800 & 113,563 & 1,135.6 \\
\bottomrule\end{tabularx}
\end{table}

\subsection{Acquisition cost and repeated deployment}
\label{sec:app-cost}
Table~\ref{tab:app-cost} reports the executed interaction cost of PAIRS,
including fitting and calibration branches, repeated prefixes, and
repeated reference branches. Three adapter fits share each acquired pool.
PAIRS measures alternative outcomes during acquisition and applies the
learned correction at subsequent decisions without repeating those
alternative executions. For $N$ deployment episodes, the acquisition
component of the amortized interaction cost is $C_{\rm acquire}/N$,
separating the one-time supervision cost from per-decision adapter reuse.

\subsection{Extended Baselines, Operator Conditioning, and Non-Actuator Physics Shifts}
\label{sec:app-extended-baselines}
Table~\ref{tab:app-full-baselines} provides the full budget-grouped
baseline comparison on PushT under $\times 0.5$ attenuation and Button
under $+30^\circ$ rotation, including persistent test-time training
variants and shifted-only oracle upper bounds marked with $^\ast$ that
assume access to hidden regime labels unavailable to PAIRS.
Table~\ref{tab:app-conditioning-drawer} reports the learned operator
condition numbers $\kappa(M)$, showing why Latent Action SysID collapses
in 4D action space while PAIRS remains well-conditioned. Finally, Table~\ref{tab:app-internal-physics} details the non-actuator
sluggish plant shift on PushT in Section~\ref{sec:reuse}.

\begin{table*}[t]
\centering\small
\caption{\textbf{Extended baseline and oracle comparison on PushT and Button.}
Final-step success rates in percent on identical held-out seeds, using $n{=}50$ on PushT $\times 0.5$, $n{=}20$ on Button $+30^\circ$, and $n{=}30$ for Strong/Oracle FT on Button.
Avg.\ weights all four columns equally, and oracle rows marked with $^\ast$ use hidden regime labels unavailable to PAIRS.}
\label{tab:app-full-baselines}
\renewcommand{\arraystretch}{1.04}\setlength{\tabcolsep}{6pt}
\begin{tabularx}{0.88\textwidth}{@{}l*{5}{>{\centering\arraybackslash}X}@{}}\toprule
\rowcolor{tablegray} & \multicolumn{2}{c}{\textbf{PushT} $\times 0.5$} & \multicolumn{2}{c}{\textbf{Button} $+30^\circ$} & \\
\cmidrule(lr){2-3}\cmidrule(lr){4-5}
\rowcolor{tablegray} Method & Shf. & Nom. & Shf. & Nom. & \textbf{Avg.} \\
\midrule
\multicolumn{6}{@{}l}{\textit{Online test-time training with zero offline episodes}} \\
Frozen / LE-WM~\cite{lewm2026} & 10.0 & \textbf{74.0} & 0.0 & \textbf{95.0} & 44.8 \\
AdaJEPA-5step~\cite{adajepa2026} & 28.0 & 56.0 & --- & --- & --- \\
OpTTA~\cite{mete2026optta} & 30.0 & 60.0 & 0.0 & \textbf{95.0} & 46.3 \\
OpTTA + Dense Replay & 34.0 & 34.0 & 0.0 & \textbf{95.0} & 40.8 \\
\midrule
\multicolumn{6}{@{}l}{\textit{Same-pool offline adaptation without hidden regime labels}} \\
Strong Factual FT & 12.0 & 64.0 & 0.0 & 90.0 & 41.5 \\
Matched-Budget OpTTA & 28.0 & 28.0 & 0.0 & \textbf{95.0} & 37.8 \\
Latent SysID~\cite{soni2026sandwich} & 48.0 & 38.0 & 0.0 & 0.0 & 21.5 \\
GAT~\cite{hanna2017gat,desai2020garat} & 14.0 & 24.0 & 25.0 & 10.0 & 18.3 \\
\rowcolor{dopplerteal} \textbf{PAIRS} & \textbf{66.7} & 69.3 & \textbf{56.7} & \textbf{95.0} & \textbf{71.9} \\
\midrule
\multicolumn{6}{@{}l}{\textit{Shifted-only oracle upper bounds using hidden regime labels}} \\
Oracle-Shifted FT$^\ast$ & 32.0 & 46.0 & 0.0 & 93.3 & 42.8 \\
Matched-Budget OpTTA$^\ast$ & 42.0 & 18.0 & 0.0 & 95.0 & 38.8 \\
Latent SysID$^\ast$ & 72.0 & 24.0 & 0.0 & 0.0 & 24.0 \\
GAT$^\ast$~\cite{hanna2017gat,desai2020garat} & 16.0 & 16.0 & 10.0 & 0.0 & 10.5 \\
\bottomrule
\end{tabularx}
\end{table*}

\begin{table}[htbp]
\centering\small
\caption{\textbf{Operator conditioning $\kappa(M)$ across 2D PushT and 4D Button.}
Ill-conditioned inversion at $\kappa{=}8.13$ causes Latent Action SysID to collapse on 4D Button, whereas the Lie-group operator of PAIRS remains nearly isometric at $\kappa{=}1.02$.}
\label{tab:app-conditioning-drawer}
\setlength{\tabcolsep}{3pt}\renewcommand{\arraystretch}{1.12}
\begin{tabularx}{\columnwidth}{@{}>{\raggedright\arraybackslash}Xccc@{}}\toprule
\rowcolor{tablegray} Method & PushT $\kappa(M)$ & Button $\kappa(M)$ & Button Shf.\ \% \\\midrule
Latent SysID & 1.09 & 8.13 & 0.0 \\
\rowcolor{dopplerteal} \textbf{PAIRS} & \textbf{1.00} & \textbf{1.02} & \textbf{56.7} \\
\bottomrule
\end{tabularx}
\end{table}

\begin{table}[htbp]
\centering\small
\caption{\textbf{Non-actuator internal physics shift on PushT.}
Sluggish plant-impedance shift with $k_p{:}100{\to}40$, $k_v{:}20{\to}30$, and T-block mass $2.5\times$ across $n{=}50$ episodes without action modification, averaged over three training seeds.}
\label{tab:app-internal-physics}
\setlength{\tabcolsep}{3pt}\renewcommand{\arraystretch}{1.12}
\begin{tabularx}{\columnwidth}{@{}>{\raggedright\arraybackslash}Xccc@{}}\toprule
\rowcolor{tablegray} Method & Nom.\ \% & Shf.\ \% & Mean \% \\\midrule
Frozen / LE-WM~\cite{lewm2026} & \textbf{74.0} & 2.0 & 38.0 \\
OpTTA, $\rho{=}0.1$~\cite{mete2026optta} & 60.0 & \textbf{24.0} & 42.0 \\
RWR~\cite{peters2007rwr} & 48.7$\pm$4.1 & 21.3$\pm$3.8 & 35.0 \\
\rowcolor{dopplerteal} \textbf{PAIRS} & 72.0$\pm$0.0 & 21.3$\pm$9.6 & \textbf{46.7} \\
\bottomrule
\end{tabularx}
\end{table}

\section{Implementation Details}
\label{sec:app-implementation}
\label{sec:app-protocol}

\subsection{LE-WM checkpoints and pretraining}
\label{sec:app-pretraining}

\paragraph{Model and data.}
We use task-specific LE-WM~\cite{lewm2026} checkpoints for the primary
comparison. PushT~\cite{chi2023diffusionpolicy},
Reacher~\cite{tassa2018control}, TwoRoom~\cite{lewm2026}, and
OGBench Cube~\cite{park2025ogbench} use the official pretrained LE-WM
checkpoints with the corresponding expert-pushing, random-control,
navigation, and expert cube datasets.
For PushCube~\cite{tao2024maniskill3}, Door~\cite{zhu2020robosuite},
and MetaWorld Drawer Open and Button Press~\cite{yu2019metaworld},
we train task-specific models on 10,000 nominal trajectories per task
with the LE-WM prediction and SIGReg losses.

\paragraph{Architecture and optimization.}
RGB inputs are $224\times224$. The ViT-Tiny encoder uses $14\times14$
patches and $192$-dimensional features. The predictor has six transformer
layers, 16 attention heads, a $2048$-dimensional MLP, and three context
frames. Each model action block groups five physical commands. Its action
encoder matches the task action dimension. Robot-task pretraining uses AdamW with learning rate $5\times10^{-5}$,
weight decay $10^{-3}$, batch size 128, bfloat16 precision, gradient
clipping at 1, and 100 epochs, with SIGReg weight $0.09$, 17 knots, and
1,024 projections.

\paragraph{Shared initialization.}
The task-specific checkpoint is fixed before adaptation fitting,
calibration, and testing. All primary methods share that checkpoint
and base planner. The three adapter-fitting seeds do not independently
pretrain the AWM. The separate PushT acquisition and C-JEPA transfer
study retains its own fixed agents and evaluation protocol.
Our release package contains the trained PAIRS action adapters for all
eight tasks across three seeds per task, archived evaluation summaries,
and companion rollout videos. Official LE-WM checkpoints are referenced
by their upstream identifiers.

\subsection{Task execution and acquisition}
\label{sec:app-execution}

PAIRS and the compared methods start from the same task-specific LE-WM~\cite{lewm2026}
agent. Robot-task agents combine training-trajectory proposals with local
world-model planning. Each method receives the same current observation,
goal, and five-action factual response prefix. CEM uses 300 samples,
30 iterations, 30 elites, and a horizon of five model blocks. Each block
contains five physical commands. Table~\ref{tab:app-task-protocol} gives
physical budgets, replanning intervals, and held-out context counts.

\begin{table}[t]\centering\small
\caption{\textbf{Primary task execution and acquisition.}
Budgets and replanning intervals count physical commands, and Fit and Cal.\ count contexts per condition with the validation quarter inside Fit.}
\label{tab:app-task-protocol}
\setlength{\tabcolsep}{2pt}\renewcommand{\arraystretch}{1.12}
\begin{tabularx}{\columnwidth}{c*{5}{>{\centering\arraybackslash}X}}\toprule
\rowcolor{tablegray} Task & Budget & Replan & Test & Fit & Cal. \\\midrule
PushT~\cite{chi2023diffusionpolicy} & 50 & 25 & 50 & 192 & 48 \\
PushCube~\cite{tao2024maniskill3} & 50 & 5 & 30 & 32 & 24 \\
Door~\cite{zhu2020robosuite} & 80 & 5 & 20 & 96 & 48 \\
Drawer~\cite{yu2019metaworld} & 150 & 5 & 20 & 32 & 8 \\
Button~\cite{yu2019metaworld} & 150 & 5 & 20 & 32 & 8 \\
Reacher~\cite{tassa2018control} & 50 & 25 & 30 & 192 & 48 \\
TwoRoom~\cite{lewm2026} & 50 & 25 & 30 & 192 & 48 \\
OGBench Cube~\cite{park2025ogbench} & 50 & 25 & 30 & 192 & 48 \\
\bottomrule\end{tabularx}
\end{table}

The command transformations are illustrated in
Figure~\ref{fig:dynamics-shifts}. All acquisition branches within a
context share the goal and test dynamics. The restorable context includes
the physical state, observation and action histories, pending commands,
and required controller and random state. A repeated reference branch
checks execution consistency. New predictor-control evaluations additionally
verify the archived factual commands, RGB prefix, and goal image exactly.

PAIRS constructs candidate branches from the base proposals. The native
four tasks use identity, gain and temporal-lead corrections, and CEM elite
proposals. Robot rotations use a fixed grid of translational corrections.
PushCube includes temporal leads and vertical translations. Candidate
families are fixed before held-out evaluation and preserve the task action
limits. All branches are executed from the common context, with the frozen
agent continuing to replan within each branch.

Fitting, validation, calibration, and test roles are separated by context.
The primary native pools contain 192 fitting contexts and 48 calibration
contexts per condition. Door uses 96 and 48, Drawer and Button each use
32 and 8, and PushCube uses 32 and 24. A grouped quarter of the fitting
contexts is used for validation. Physical interaction counts are reported
in Table~\ref{tab:app-cost}.

\subsection{Adapters, prediction updates, and calibration}
\label{sec:app-optimization}

\paragraph{PAIRS.}
PAIRS trains a unified continuous action-space adapter across arbitrary
action dimensions $d_a$ without per-task templates or hidden regime
labels. A training-only structured SVD projection standardizes the
prefix command--response context $z$. The spatial correction operator is
parameterized on the similarity Lie group
$\mathrm{Sim}(d_a) = \mathbb{R}_+ \times \mathrm{SO}(d_a)$ via a global
isotropic log-scale and skew-symmetric matrix exponential, combined with
a 5-tap zero-DC-gain depthwise temporal filter $K_{\mathrm{zdc}}$.
An automatic positivity subspace mask computed from empirical candidate
perturbations satisfying $\sigma_d > 10^{-3}\max_j\sigma_j$ restricts
adaptation to excited action channels and preserves exact identity on
unexcited dimensions.

Each of five bootstrap ensemble members optimizes the exact pairwise
probability-ratio loss in Equation~\eqref{eq:causal-loss} using a
heavy-tailed Cauchy policy log-density
$\log\pi(\mathbf a \mid \mu) = -\log(1 + \|\mathbf a - \mu\|^2 / \sigma^2)$
with $\sigma = 0.25\,s_a$, where $s_a$ is the empirical perturbation
scale. Optimization combines gentle Lie-algebra $L_2$ regularization of
$0.05$ on global log-scale, $0.025$ on skew parameters, and $0.10$ on
temporal weights, using AdamW with learning rate $0.03$, weight decay
$10^{-4}$, gradient clipping at $1.0$, up to 180 updates, and patience 40.
To decide when to intervene without regime labels, each member fits an
$L_2$-regularized linear logistic gate with $C{=}0.5$ on observable
operator rescue-versus-harm contrasts against the frozen action.

Held-out calibration contexts select a conservative lower-confidence-bound
threshold $\tau$ on the grid $\{0.15, 0.20, \ldots, 0.90, 1.01\}$ using
$p_{\mathrm{lcb}}(z) = \bar{p}(z) - 0.5\,\mathrm{std}(p(z))$ together
with an empirical nearest-neighbor support radius. Whenever the gate or
support check rejects intervention, or calibration selects $\tau{=}1.01$,
PAIRS outputs the frozen base action unchanged.

\paragraph{AdaJEPA: online factual adaptation.}
AdaJEPA~\cite{adajepa2026} updates the final predictor block and
normalization at learning rate $5\times10^{-4}$ and the visual projector
at $10^{-5}$. It uses one Adam step per replanning event, the five most
recent executed blocks, and stop-gradient targets. Model weights,
optimizer, and replay buffer reset independently for each evaluation
context.

\paragraph{Factual FT and Do-JEPA-P.}
Factual FT fits a centered rank-16 prediction adapter on observed
transitions, while Do-JEPA-P~\cite{resani2026dojepa} adds the paired
action-effect loss of its published planning variant. Both share the
exact same execution pool, frozen encoder, and predictor weights as
PAIRS. For predictor-trunk features $h$ and a neutral-action reference
$h_0$ retaining training means on constant channels, the adapted
prediction is
{\small
\begin{equation}
\widetilde F(S,a)=F(S,a)+g(h(S,a)-h_0(S)),\; g(v)=BAv,
\end{equation}
}
with $B$ initialized to zero. Factual FT optimizes $\mathcal L_{\rm fact}$,
whereas Do-JEPA-P adds the matched effect contrast relative to the
executed base-policy reference branch $a_{\rm ref}$:
\begin{align}
\mathcal L_{\rm fact}&=\mathbb E\|\widetilde F(S,a)-S'^{a}\|_2^2,\\
\mathcal L_{\rm pair}&=\mathcal L_{\rm fact}
+\tfrac12\mathbb E\|\Delta\widetilde F-\Delta S'\|_2^2,
\end{align}
where $\Delta\widetilde F=\widetilde F(S,a)-\widetilde F(S,a_{\rm ref})$
and $\Delta S'=S'^{a}-S'^{\rm ref}$ on the first post-prefix block. Both
add a weight-10 five-block base-preservation penalty, train with Adam at
learning rate $10^{-4}$, batch size 64, and 10 epochs, and select
validation checkpoints with five-block error at most $1.2\times$ that of
the frozen model.

\paragraph{Action-space baselines and ablations.}
All ablations in Table~\ref{tab:correspondence} share the exact same
continuous Lie-group adapter, feature projection, pool, and seeds as
PAIRS. \textbf{Shuffled} permutes candidate-to-outcome assignments within
each context. \textbf{RWR}~\cite{peters2007rwr} and \textbf{Best-of-N BC}
drop within-context pairing and fit unpaired reward-weighted or
top-outcome actions across the mixed pool. \textbf{w/o Calibrated Gate}
removes the calibration threshold and always applies the adapter. In
Appendix~\ref{sec:app-reuse-details}, \textbf{Unpaired} exchanges ranking
targets across contexts within each partition.

\subsection{Statistical units and outcome readouts}
\label{sec:app-statistics}

The primary evaluation uses 230 matched held-out initial states per
condition across the eight tasks, comprising 50 on PushT, 30 on PushCube,
Reacher, TwoRoom, and Cube, and 20 on Door, Drawer, and Button. Three
adapter fits share each acquisition pool and are averaged within each
task before computing the eight-task mean. Final-step task success is the
primary metric, evaluated using the goal-state predicates of each
benchmark interface. Graded task progress may also supervise preference
construction without replacing the final binary success metric.

\twocolumn[{%
\section{Qualitative Results and Video Guide}
\label{sec:app-videos}
Figure~\ref{fig:app-contact-reacher-rollouts} complements
Figure~\ref{fig:same-start-rollouts} with matched-start closed-loop
rollouts on Reacher, TwoRoom, and OGBench Cube, where PAIRS rescues
failed shifted trajectories. On PushCube at $93.3\%$ and Door at
$90.0\%$, receding-horizon replanning already absorbs the shift, so the
calibrated gate of PAIRS preserves base execution.

\vspace{4pt}
\begin{minipage}{\textwidth}
\centering
\includegraphics[width=\textwidth]{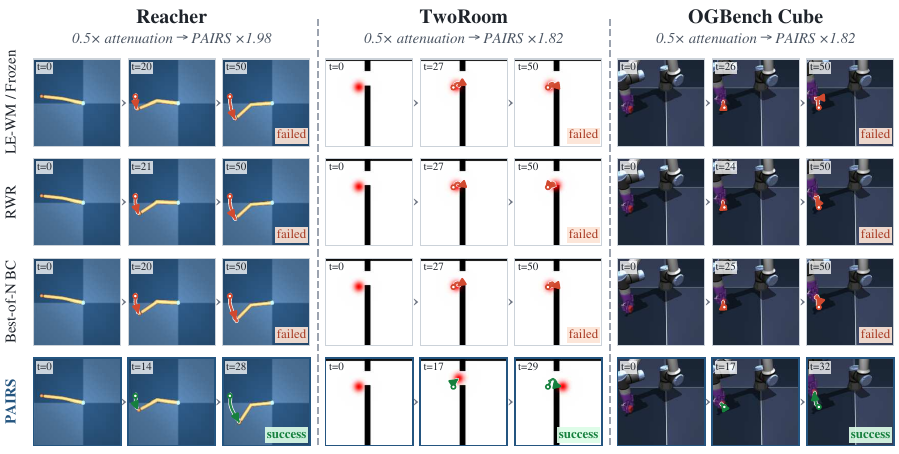}
\captionof{figure}{\textbf{Additional closed-loop rollouts under command attenuation.}
Matched-start trajectories comparing Frozen / LE-WM~\cite{lewm2026},
RWR~\cite{peters2007rwr}, Best-of-N BC, and PAIRS on DMControl
Reacher~\cite{tassa2018control}, LE-WM TwoRoom~\cite{lewm2026}, and
OGBench Cube~\cite{park2025ogbench} under $0.5\times$ attenuation.
On-frame arrows trace executed motion in terracotta for failed baselines
and green for PAIRS, with green and red outcome tags.}
\label{fig:app-contact-reacher-rollouts}
\end{minipage}
\vspace{6pt}
}]

Six companion H.264 videos recorded from the released PAIRS checkpoints
compare Frozen / LE-WM~\cite{lewm2026}, RWR~\cite{peters2007rwr},
Best-of-N BC, PAIRS-Shuffled, and PAIRS alongside the goal reference at
\href{https://huggingface.co/OpenCausaLab/PAIRS/tree/main/videos}{\texttt{OpenCausaLab/PAIRS/videos}},
with direct browser playback linked below:
\begin{itemize}\setlength{\itemsep}{2pt}\setlength{\topsep}{3pt}
\item \textbf{Video 1 --- \href{https://huggingface.co/OpenCausaLab/PAIRS/blob/main/videos/01_PushT.mp4}{PushT}}~\cite{chi2023diffusionpolicy}: object alignment under $0.5\times$ attenuation via scale inverse $\times 2.03$.
\item \textbf{Video 2 --- \href{https://huggingface.co/OpenCausaLab/PAIRS/blob/main/videos/02_Drawer_Open.mp4}{Drawer Open}}~\cite{yu2019metaworld}: MetaWorld handle contact and pulling under $+30^\circ$ rotation.
\item \textbf{Video 3 --- \href{https://huggingface.co/OpenCausaLab/PAIRS/blob/main/videos/03_Button_Press.mp4}{Button Press}}~\cite{yu2019metaworld}: MetaWorld button press under $+30^\circ$ rotation via inverse $-30.1^\circ$.
\item \textbf{Video 4 --- \href{https://huggingface.co/OpenCausaLab/PAIRS/blob/main/videos/04_Reacher.mp4}{Reacher}}~\cite{tassa2018control}: DMControl arm reaching under $0.5\times$ attenuation via $\times 1.98$.
\item \textbf{Video 5 --- \href{https://huggingface.co/OpenCausaLab/PAIRS/blob/main/videos/05_TwoRoom.mp4}{TwoRoom}}~\cite{lewm2026}: LE-WM doorway traversal under $0.5\times$ attenuation via $\times 1.82$.
\item \textbf{Video 6 --- \href{https://huggingface.co/OpenCausaLab/PAIRS/blob/main/videos/06_OGBench_Cube.mp4}{Cube}}~\cite{park2025ogbench}: OGBench cube placement under $0.5\times$ attenuation via $\times 1.82$.
\end{itemize}

\newpage
\paragraph{Experimental notes.}
All primary quantitative comparisons in Tables~\ref{tab:main}
and~\ref{tab:nominal} evaluate every baseline and PAIRS from identical
held-out initial states under a shared frozen LE-WM~\cite{lewm2026}
checkpoint and planner, averaging across three training seeds per task.
Do-JEPA-P~\cite{resani2026dojepa} follows the published centered
planning-adapter formulation on the shared backbone. Online factual
methods, namely AdaJEPA~\cite{adajepa2026} and OpTTA~\cite{mete2026optta},
update online per episode, whereas same-pool offline baselines, namely
Factual FT, Do-JEPA-P, Latent SysID, GAT, RWR, Best-of-N BC, and PAIRS,
share the exact same acquired execution pool without hidden regime labels.
Qualitative rollouts and companion videos illustrate matched-start
trajectories from the released checkpoints, while all reported metrics
aggregate over the full held-out evaluation sets.

\end{document}